%% file: main.tex
\pdfoutput=1
\documentclass{article}
\usepackage{accio}
\usepackage{microtype}
\newcounter{algorithm}
\newenvironment{policyloop}{\par\medskip\noindent\minipage{\linewidth}\small
  \refstepcounter{algorithm}\hrule\vspace{4pt}\textbf{Algorithm \thealgorithm\quad SkyCUA Dual-Route Inference Loop}\par\vspace{3pt}\hrule\vspace{3pt}}
  {\par\vspace{3pt}\hrule\endminipage\par\medskip}
\input{sky-title}
\input{sky-resources}
\newcommand{\authoremail}[1]{\href{mailto:#1}{\texttt{#1}}}
\author{\texorpdfstring{%
  \paperauthor{Yuhan Guo}{1,2,3}\quad
  \paperauthor{Pengfei Wang}{2\leadmark}\quad
  \paperauthor{Qiankun Shi}{2\leadmark\corrmark}\quad
  \paperauthor{Feng Ji}{2}\quad
  \paperauthor{Wang Qi}{4}\quad
  \paperauthor{Yidong He}{2}\\[1pt]
  \paperauthor{Sicong Xie}{2}\quad
  \paperauthor{Guannan Zhang}{2}\quad
  \paperauthor{Xin Jin}{3}\quad
  \paperauthor{Wenjun Zeng}{3\corrmark}\\[11pt]
  \affiliation{1}{Shanghai Jiao Tong University}\quad
  \affiliation{2}{Accio Team, Alibaba Group}\\[1pt]
  \affiliation{3}{Eastern Institute of Technology, Ningbo}\quad
  \affiliation{4}{Institute of Automation, Chinese Academy of Sciences}\\[1pt]
  {\bylinefont \textsuperscript{\leadmark} Project Leader\quad \textsuperscript{\corrmark} Corresponding Author}%
}{Yuhan Guo, Pengfei Wang, Qiankun Shi, Feng Ji, Wang Qi, Yidong He, Sicong Xie, Guannan Zhang, Xin Jin, Wenjun Zeng}}

\begin{document}
\vspace*{-23pt}
\maketitle
\begingroup
  \renewcommand{\thefootnote}{\corrmark}
  \footnotetext[0]{\,Wenjun Zeng (\authoremail{wzeng-vp@eitech.edu.cn})\quad
    Qiankun Shi (\authoremail{qiankun.sqk@alibaba-inc.com})}
\endgroup
\enlargethispage{2.5\baselineskip}
\vspace{-1.15cm}
\input{sections/00_abstract}
\vspace{-4ex}
\input{sections/01_intro}
\input{sections/02_related}
\input{sections/04_method}
\input{sections/05_experiments}
\input{sections/discussion}
\input{sections/06_conclusion}

\clearpage
\begingroup
\small
\setlength{\bibsep}{4pt}

\endgroup

\clearpage
\accioappendix
\input{sections/99_appendix}
\end{document}

%% file: sky-title.tex
\title{\texorpdfstring{%
  \vspace{-6pt}%
  \fontsize{18}{20}\selectfont
  \maxsizebox{\linewidth}{!}{%
    \llap{\raisebox{-.019em}{\includegraphics[height=.747em]{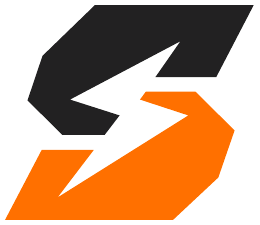}}\kern.15em}%
    SkyCUA}\\[1pt]%
  \fontsize{14}{17}\selectfont
  \maxsizebox{\linewidth}{!}{Towards Real-Time Computer-Use Agents}%
  \vspace{-6pt}%
}{SkyCUA: Towards Real-Time Computer-Use Agents}}

%% file: sky-resources.tex
\newcommand{\projectpageurl}{accio-org.github.io/SkyCUA}
\newcommand{\githubrepourl}{github.com/Accio-org/SkyCUA}
\newcommand{\huggingfaceurl}{huggingface.co/collections/Accio-Lab/skycua}
\newcommand{\projectglobe}{%
  \tikz[baseline=1.5pt,x=.47em,y=.47em,draw=cyan!65!blue,line width=.045em]{%
    \draw (0,1) circle (1) (0,1) ellipse (.48 and 1);
    \draw (-1,1)--(1,1) (-.866,.5)--(.866,.5) (-.866,1.5)--(.866,1.5);
  }%
}
\newcommand{\resourceicon}[1]{\raisebox{-1.5pt}{\includegraphics[height=1.05em]{logo/#1.pdf}}}
\newcommand{\resourceaddress}[1]{\href{https://#1}{\textcolor{DeepBlue}{#1}}}
\AddToHook{env/abstract/end}{%
  \par\vspace{.5\baselineskip}\noindent
  \begingroup
  \renewcommand{\arraystretch}{1.18}%
  \begin{tabular}{@{}c@{\hspace{.5em}}>{\fontfamily{ptm}\bfseries}l@{\hspace{.9em}}l@{}}
    \projectglobe & Project Page: & \resourceaddress{\projectpageurl}\\
    \resourceicon{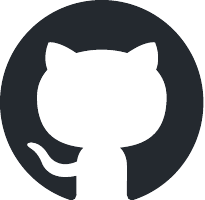} & GitHub Repo: & \resourceaddress{\githubrepourl}\\
    \resourceicon{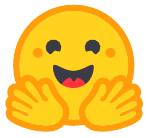} & Hugging Face: & \resourceaddress{\huggingfaceurl}
  \end{tabular}\par
  \endgroup
}

%% file: sections/00_abstract.tex
\begin{abstract}
Computer-use agents rely on vision-language models to map screenshots to actions. Generating a reasoning trace before every click delays execution. We introduce SkyCUA, a dual-speed framework that learns direct action prediction while preserving explicit reasoning on a shared frozen backbone. First, learned thinking slots and structured heads let a fast policy predict clicks in one forward pass. Second, we distill a slow teacher's pre-action hidden state into the fast action slot so the fast policy can act without generating a rationale. Third, fast--slow collaboration routes difficult steps to the frozen model to act and leave a short plan for subsequent fast steps. SkyCUA reduces response times on reactive tasks and in real-time games. Across desktop, web, and mobile web tasks, it consistently reduces inference time and outperforms native reasoning on most multi-step benchmarks.
\end{abstract}

%% file: sections/01_intro.tex
\section{Introduction}
\label{sec:intro}

Computer-use agents act on screenshots of desktop applications and websites, including mobile web interfaces~\citep{scalewob2026,xie2024osworld,zhou2024webarena}. Long inference times can cause agents to miss moving targets~\citep{openai2026skydive,quickgamebench2026} and delay multi-step tasks. Yet disabling explicit reasoning in our 27B backbone cuts WebArena-282 completion from 54.26\% to 40.78\%.

\begin{figure}[!ht]
  \centering
  \includegraphics[width=0.94\linewidth]{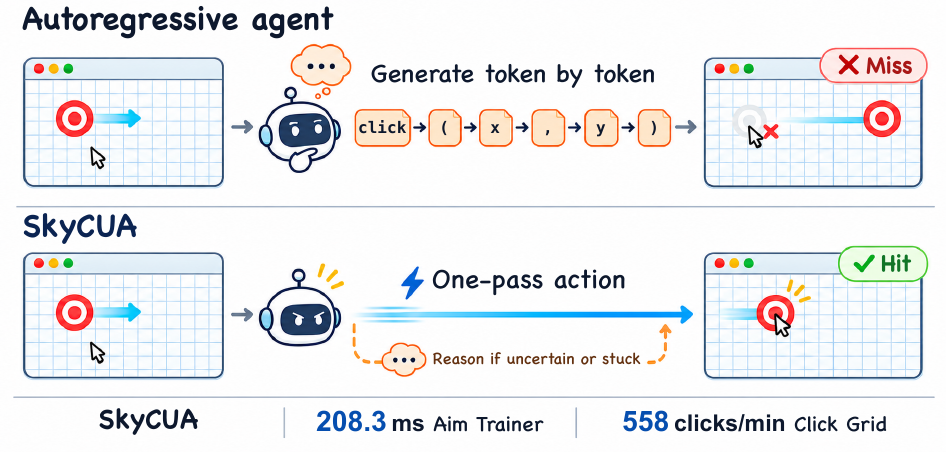}
  \caption{\textbf{Action latency in computer use.} SkyCUA predicts a click in one forward pass. The two measurements report response time and sustained throughput for SkyCUA-9B.}
  \label{fig:intro}
\end{figure}

We aim to build a real-time computer-use agent that achieves single-pass action speed while preserving the decision quality of explicit reasoning, where three progressive challenges arise. First, eliminating autoregressive decoding overhead requires predicting both the operation type and fine-grained spatial coordinates in one forward pass without losing localization precision. Second, learning directly from demonstrated actions tells the policy which target an expert selected but rarely explains why it beat visually similar alternatives, leaving the policy to infer the strategy from the chosen action alone. Third, many interactive actions depend on strategic choices made several screens earlier or require changing tactics when routine clicks stall, which can call for guidance across steps.

Explicit reasoning helps GUI agents decompose tasks and reflect on past actions~\citep{uitars2025,wang2025opencua}. Web agents can also draw on factual and procedural knowledge about a site to choose their next action~\citep{guo2026webcogreasoner}. Generating a rationale before every action, however, delays even routine clicks. Direct action prediction reduces decoding time~\citep{guiprism2026}, while hidden-state distillation transfers reasoning during training~\citep{deng2023implicit}. Decision models such as Jev avoid autoregressive decoding by scoring supplied options in one forward pass~\citep{yang2026jev}. For GUI agents, changing target locations and open-ended text inputs make it impractical to enumerate complete actions in advance.

To bridge these gaps, we introduce \textbf{SkyCUA}, which pairs a fast action policy with a slow reasoning policy on a shared frozen vision-language backbone. To predict a click in one pass (Figure~\ref{fig:intro}), the fast policy selects an operation from the action schema and a location from a finite grid defined by the current screen's visual tokens. We align supervision across two timescales at the \textbf{latent state immediately before action prediction}. At the current step, a frozen teacher reads an explicit rationale, and the fast policy distills the resulting pre-action state so it can act without generating a rationale. Across steps, when a decision is ambiguous or progress stalls, the frozen slow policy intervenes for one step and passes a short plan to guide subsequent fast actions. We also describe an optional training objective for predicting the plan-conditioned state from the task and history alone. On Aim Trainer, SkyCUA-9B lowers mean response time from 2,091 to 208.3 milliseconds per target relative to native reasoning. On WebArena-282, SkyCUA-27B raises task completion from 54.26\% to 62.77\% while cutting model time per task from 134.0 to 32.8 seconds, and reaches 65.62\% on OSWorld-50 and 84.57\% on ScaleWoB-162 (Table~\ref{tab:tasks}).

Our contributions span architecture, training, and dual-speed collaboration in three aspects.
\begin{itemize}[leftmargin=*,nosep]
\item \textbf{Unified Dual-Speed Architecture.} We augment a frozen vision-language backbone with learned slots, lightweight adapters, and structured spatial heads, enabling one-pass grounded clicks while preserving native explicit reasoning on the same weights.
\item \textbf{Pre-Action Reasoning Internalization.} We distill a slow teacher's pre-action hidden state into the fast action slot, providing a fixed-size supervision target regardless of rationale length so the fast policy can use this supervision without decoding a rationale.
\item \textbf{Fast--Slow Collaboration and Empirical Analysis.} We couple on-demand slow-policy intervention and short-plan handoff with single-step fast execution, demonstrating substantial speedups and completion gains on interactive benchmarks while characterizing remaining boundaries on games and static grounding.
\end{itemize}

%% file: sections/02_related.tex
\section{Related Work}
\label{sec:related}

\textbf{From grounding to interactive control.}
A GUI agent must connect an instruction to a control on the screen~\citep{seeclick2024,wu2024osatlas}. Single-screen tests isolate this skill on dense interfaces with small targets~\citep{li2025screenspotpro,xie2025osworldg}, while recorded trajectories also test which operation to perform given the preceding actions~\citep{deng2023mind2web,li2024androidcontrol}. In a live environment, each action determines what the agent sees next~\citep{scalewob2026,xie2024osworld,zhou2024webarena}. A sequence of correctly targeted clicks can still stall a task if the agent fails to recognize that its strategy is ineffective.

\textbf{Latency and action prediction.}
In real-time interaction~\citep{openai2026skydive}, a target can move while an agent decides where to click~\citep{quickgamebench2026}. This makes response time an important part of grounding evaluation~\citep{timetoground2026}. To avoid decoding coordinates as text, an agent can use a dedicated action token to score visual patches~\citep{guiactor2025} or recover spatial cues from the backbone's attention maps~\citep{tag2024,guiaima2025}. To select an operation, a policy can score candidate actions in latent space~\citep{guijepa2026} or use specialized heads to predict the operation and its arguments, as in GUI-PRISM~\citep{guiprism2026}. SkyCUA combines a learned pointer with attention from the backbone and refines the click within the selected patch.

\textbf{Learning from reasoning.}
An agent can spend several internal steps on a decision without generating text. Feeding intermediate states back into a model supports iterative reasoning~\citep{hao2024coconut} and can guide a visual search from broad regions to individual controls~\citep{relavis2026}. Distillation offers another way to transfer reasoning and memory. A teacher can convey a rationale through its hidden states~\citep{deng2023implicit} or use additional context to guide what an agent should remember across steps~\citep{guisd2026}. SkyCUA aligns the fast action slot with the teacher's state immediately before the command, so the fast policy can use a fixed number of slots in one forward pass.

\textbf{When to invoke a slower policy.}
A fast policy can handle routine actions while a planner supplies subgoals~\citep{swiftsage2023}. A GUI agent may need more computation to inspect a small target~\citep{ishift2025} or to recover when repeated actions fail to advance the task~\citep{wei2026steplevel}. The two policies also need a way to communicate. In real-time games, a slow model can transmit continuous features to a reactive policy~\citep{latentbridge2026}. In SpeedCUA, a larger supervisor can give an executor a plan or take over a difficult task~\citep{speedcua2026}. SkyCUA shares a frozen backbone across both policies and limits each intervention to one action. A short plan can guide subsequent fast steps as the screen changes.

%% file: sections/04_method.tex
\section{The SkyCUA Framework}
\label{sec:method}

\textbf{Motivation.}
Consider downloading the March invoice as a PDF. Selecting the correct row on the current screen requires single-step visual reasoning, whereas choosing the PDF format several menus later depends on carrying an earlier decision across changing screens. Both forms of reasoning can supervise a fast action policy, but they operate at different timescales and must be bridged without sacrificing single-pass execution speed.

\begin{figure}[!ht]
  \centering
  \includegraphics[width=\linewidth]{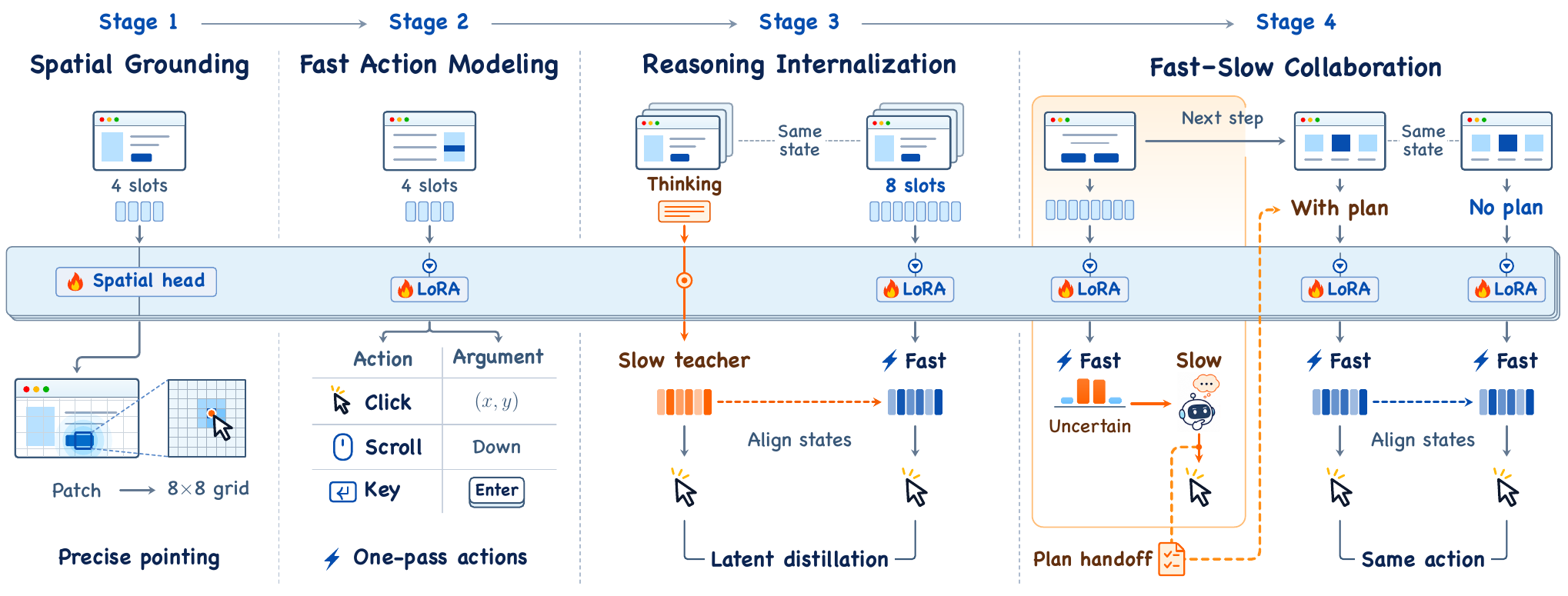}
  \caption{\textbf{Four stages of SkyCUA training.} The fast policy first learns to locate targets and predict actions. In Stage~3, it matches the slow teacher's decision state without seeing the teacher's reasoning. In Stage~4, the slow policy can take one step and pass on a plan. The optional paired objective uses the same next screen with and without the plan.}
  \label{fig:method}
\end{figure}

\textbf{Overview.}
SkyCUA shares one frozen vision-language model (VLM) between a fast action policy and a slow reasoning policy, mapping each multimodal observation $x_t$ to an executed GUI action $a_t$ (Figure~\ref{fig:method}). Following the three designs introduced in the abstract, we organize the framework into four linked components. Section~\ref{sec:architecture} defines the dual-speed architecture that extracts a fast action state $h_t$ in one pass while keeping the original model intact for explicit reasoning. Section~\ref{sec:foundation} builds the fast predictor from spatial grounding (Stage~1) to structured action modeling (Stage~2). Section~\ref{sec:internalize} internalizes single-step rationales into $h_t$ via pre-action state distillation (Stage~3). Finally, Section~\ref{sec:collaboration} couples fast execution with on-demand slow intervention and plan handoff (Stage~4) to produce the final action stream. Table~\ref{tab:curriculum} summarizes the supervision and prediction target across all four stages.

\subsection{Unified Dual-Speed Architecture}
\label{sec:architecture}

This module takes the multimodal observation $x_t$ and an optional prior plan $p_{<t}$ as input, and outputs either a compact fast action state $h_t$ with visual features $F$ on the fast path or an explicit command and short plan on the slow path.

\textbf{One screen, one action.}
Let $x_t$ denote the goal, the current screen, and the available interaction history at step $t$. We allocate most visual tokens to the current screen, which supplies all candidate click locations, while earlier screenshots and actions provide temporal context. A plan $p_{<t}$ from an earlier step, if present, enters as a separate segment so that we can remove the plan during training without altering the observed history.

\textbf{Fast path.}
We attach low-rank adapters (LoRA)~\citep{hu2022lora} to selected projections of the frozen VLM. The full agent processes eight learned thinking slots and a final action slot in one pass. We read the language decoder's final hidden states at the action slot ($h_t$) and at the current screenshot's visual tokens ($F$). SkyCUA-9B uses the 4,096-dimensional output of layer~32 and SkyCUA-27B the 5,120-dimensional output of layer~64. During training and inference, the 9B model's full-attention layers use a bidirectional prefix through the action slot, while recurrent layers and the optional text writer remain causal.

\textbf{Slow path.}
When explicit reasoning is needed, we disable the fast adapters, omit the learned slots, and restore the backbone's original causal attention mask. The unmodified VLM then generates a rationale and a command. During training, the hidden state immediately before that command serves as the distillation target for $h_t$. During deployment, the slow command replaces the fast proposal before execution so that only one action reaches the environment.

\begin{figure}[!ht]
  \centering
  \includegraphics[width=\linewidth]{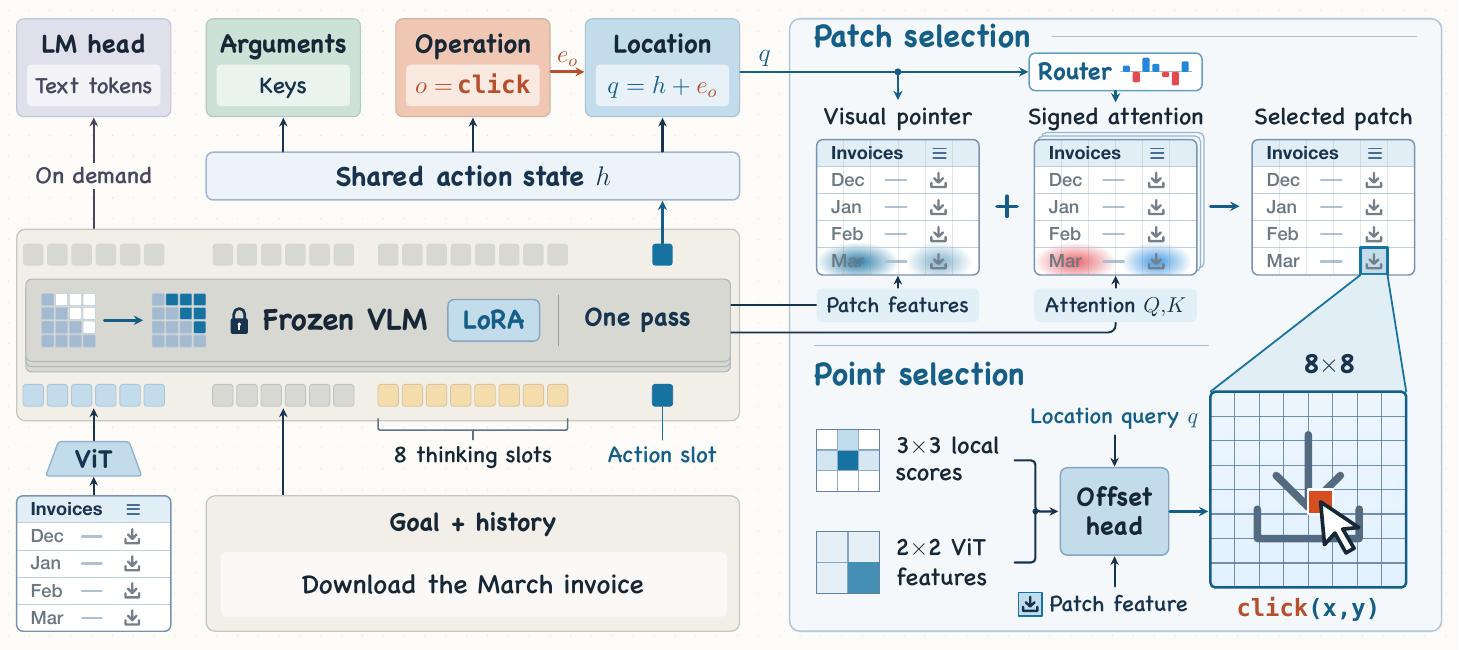}
  \caption{\textbf{One-pass click prediction.} In the 9B fast path, full-attention layers use a bidirectional prefix mask. Dark blue marks the added links. The offset head picks one of 64 points.}
  \label{fig:ground}
\end{figure}

\subsection{From Grounding to Fast Actions (Stages 1--2)}
\label{sec:foundation}

We train the fast path heads to locate controls in Stage~1 and predict complete actions $a_t$ across platforms in Stage~2.

\textbf{Stage 1. Spatial grounding.}
We first train four thinking slots and a spatial head on about 89,000 grounding examples while keeping the backbone frozen. The spatial head selects a coarse image patch and refines a click point within it (Figure~\ref{fig:ground}). Negative examples teach the head to detect when a requested control is absent from the screen.

\textbf{Signed attention fusion.}
The location query $q=h_t+e_o$ adds an embedding of operation $o$ to the action state. The pointer scores patch $j$ by the scaled dot product of projections of $q$ and $F_j$. In parallel, we reuse the normalized queries and keys from every full-attention layer. After applying rotary position embeddings, we compute scaled dot products between the action slot query and current patch keys for each query head. This yields 128 spatial maps across eight layers in SkyCUA-9B and 384 across sixteen in SkyCUA-27B. We standardize the scores of each head $m$ across patches to obtain $z_{mj}$, then fuse both branches (Figure~\ref{fig:ground}).
\begin{equation}
  s_j = \gamma\,\mathrm{Pointer}(q,F_j) + \sum_m w_m(q)\,z_{mj},
  \qquad p_j = \mathrm{softmax}(s)_j .
  \label{eq:fusion}
\end{equation}
In Equation~\eqref{eq:fusion}, $\gamma$ is a learned pointer scale, and each weight $w_m(q)$ combines a learned prior with a query-dependent adjustment that can take either sign. In the invoice example, a positive weight reinforces download icons while a negative weight suppresses a competing peak on the month label. Because the sign depends on $q$, each attention head adapts across operations, and the resulting distribution $p_j$ also indicates spatial uncertainty when multiple patches remain plausible.

\textbf{Local refinement.}
In both backbones~\citep{uivenus2_2026,qwen38_2026}, merging $2\times2$ patches of $16\times16$ pixels gives each visual token a $32\times32$ region of the resized screenshot. For the winning region, we retrieve four 1,152-dimensional features from the final vision encoder block (layer~27) before merging. The offset head combines these features with $q$, the selected patch feature, and local scores from a $3\times3$ neighborhood. These include standardized attention scores and patch scores relative to the winner. The head selects a cell on an $8\times8$ grid and returns its center. This gives a 4-pixel spacing along each axis of the resized image. If the selected cell contains the target point, the quantization error is at most 2 pixels per axis. For a 9B drag, the endpoint query also receives a projection of the starting patch (Appendix~\ref{app:training}).

\textbf{Stage 2. Fast action modeling.}
We activate the fast adapters and train on approximately 96,000 sample exposures across desktop, web, and mobile tasks. The operation head reads $h_t$ to score the operations valid on the current platform. Conditioned on the selected operation $o$, the spatial head chooses a patch and an offset for each point, one for a click and two for a drag. These discrete choices replace autoregressive coordinate generation. Other heads read $h_t$ directly to predict keys, scroll amounts, or task completion. The language head reuses the prefix cache to generate free-form arguments such as search queries. Action labels alone rarely explain why one plausible control should win over another, motivating Stage~3.

\begin{table}[!ht]
\centering
\caption{\textbf{Four-stage training curriculum of SkyCUA.} Each stage specifies its supervision source and the fast policy's prediction target.}
\label{tab:curriculum}
\small\renewcommand{\arraystretch}{1.18}
\begin{tabular*}{\linewidth}{@{\extracolsep{\fill}}lll@{}}
\toprule
Stage & Supervision & Fast prediction \\
\midrule
1. Spatial grounding & Target region or absence & Patch and point \\
2. Fast action modeling & Demonstrated action & Operation and fields \\
3. Reasoning internalization & Teacher after a rationale & Action without rationale \\
4. Fast--slow collaboration & Plan and subsequent actions & Next action on a new screen \\
\bottomrule
\end{tabular*}
\end{table}

\subsection{Reasoning Internalization (Stage 3)}
\label{sec:internalize}

To supply the missing rationale supervision identified in Stage~2, Stage~3 takes the Stage~2 fast policy and paired step data $(x_t, r_t)$ as input, and outputs a rationale-informed fast state $h_t$ that feeds directly into the existing action heads without generating reasoning text at inference time.

\textbf{What the teacher sees.}
Consider two download icons in adjacent rows. A slow teacher can explicitly identify the row matching the requested month before selecting the icon. Given a step rationale $r_t$, we run the frozen teacher on $(x_t,r_t)$ and extract its hidden state $h_s(x_t,r_t)$ immediately before the first token of the command. This pre-action boundary yields a single fixed-size vector regardless of how long $r_t$ is.

\textbf{What the fast policy learns.}
We expand the thinking slots from four to eight and retain up to three recent screenshots. The fast policy reads $x_t$ and its learned slots with no current rationale in the prompt, predicting the demonstrated action while aligning its action slot state $h_t$ to $h_s(x_t,r_t)$. Because all action heads read $h_t$, this distillation directly shapes the execution representation while gradients flow only through the fast path. The 27B training set for this stage contains 71,827 rows, of which 39,612 include teacher fields. We apply state matching only to examples with a valid teacher state and retain action supervision for all examples. Even with single-step rationales internalized, however, decisions that depend on earlier screens or strategic shifts still require cross-step guidance, which we address next.

\subsection{Fast--Slow Collaboration (Stage 4)}
\label{sec:collaboration}

Taking the Stage~3 fast policy, the frozen slow policy, and an extended history window of up to ten screenshots, Stage~4 orchestrates dual-speed inference and plan-conditioned training to output the final executed action $a_t$ at every step.

\textbf{One-step handoff.}
When the controller detects high uncertainty in a proposal or stalled progress in the interaction history, it invokes the slow policy for one step (Algorithm~\ref{alg:route}). The slow policy outputs a replacement command and, when helpful, a short plan $p_t$ for subsequent steps. Control then returns immediately to the fast policy on the next observation, where it grounds the plan onto the fresh screen. For example, a plan to select PDF does not hard-code where that option will appear in the newly opened menu.

\begin{policyloop}
\label{alg:route}
\begin{tabbing}
\quad\=\quad\=\quad\=\kill
\textbf{Input}\quad Goal, initial screen and empty history. Start with no plan.\\
\textbf{while} the task is active \textbf{do}\\
\>Predict one action from the current screen, history and any applicable plan.\\
\>\textbf{if} the controller detects uncertainty or stalled progress \textbf{then}\\
\>\>Run the original model with fast adapters and learned slots disabled.\\
\>\>Replace the proposal with its action and retain its short plan, if any.\\
\>\textbf{end if}\\
\>Execute one action, observe the new screen and update the history.\\
\>Return control to the fast policy for the next observation.\\
\textbf{end while}
\end{tabbing}
\end{policyloop}

\textbf{Following a plan.}
Given a plan $p_{<t}$ from an earlier intervention, we supervise the fast policy to predict the next correct action $a_t$ from $(x_t,p_{<t})$, prioritizing successful trajectories where an intervention helped the fast policy resume progress. This plan-following supervision formed the primary Stage~4 training signal for the 27B checkpoint.

\textbf{Acting without the plan.}
In an optional training variant, we construct paired views from the same state $(x_t, a_t)$, keeping the task, screenshots, and past actions identical while providing $p_{<t}$ to one fast pass and withholding it from the other. Both passes predict $a_t$, and the plan-conditioned action state supervises the plan-free pass. We form a pair only when the task and retained history specify the target action.

\textbf{A unified distillation objective.}
Both Stage~3 and the Stage~4 paired objective share one formulation. Let $h_f$ denote the fast action state and $h_s$ the slow pre-action state. The target $u_t$ and student state $v_t$ depend only on which context is withheld.
\begin{equation}
\begin{aligned}
\text{Stage 3}\quad &u_t=h_s(x_t,r_t), &v_t&=h_f(x_t),\\
\text{Stage 4 pair}\quad &u_t=h_f(x_t,p_{<t}), &v_t&=h_f(x_t).
\end{aligned}
\label{eq:targets}
\end{equation}
For both pairs in Equation~\eqref{eq:targets}, the loss combines action supervision with a masked state-alignment penalty,
\begin{equation}
\mathcal{L}=\mathcal{L}_{\mathrm{act}}+\lambda\,m_t\,D\big(v_t,\operatorname{sg}(u_t)\big).
\label{eq:distill}
\end{equation}
In Equation~\eqref{eq:distill}, $\operatorname{sg}$ stops gradients through the target, $m_t$ masks missing targets, and $D$ measures disagreement between decision states. When a Stage~4 pair is available, $\mathcal{L}_{\mathrm{act}}$ supervises both views. Appendix~\ref{app:status} describes the loss and automatic routing. Table~\ref{tab:tasks} reports task-level results for the combined policy.

%% file: sections/05_experiments.tex
\newpage
\section{Experiments}
\label{sec:experiments}

\subsection{Experimental Setup}

\textbf{Backbones and baselines.}
We build SkyCUA on \textbf{UI-Venus-2-9B}, a vision-language model post-trained for GUI tasks~\citep{uivenus2_2026}, and \textbf{Qwen3.8-27B}, a general-purpose vision-language model~\citep{qwen38_2026}. At each scale, we compare SkyCUA with two native decoding modes of the same frozen backbone. \textbf{Native Reasoning (Think)} generates an explicit reasoning trace before each action. \textbf{Native Direct (Direct)} skips the rationale and decodes the action autoregressively. For reactive tasks and live games, we also compare with \textbf{Skydive}, a real-time computer-use agent~\citep{openai2026skydive}.

\textbf{Benchmarks.}
We evaluate response speed, multi-step task completion, and single-screen grounding.
\begin{itemize}
  \item \textbf{Real-time reactive tasks and games.} We measure sustained multi-target throughput on \textbf{Click Grid $16\times16$} and single-target response latency on \textbf{Aim Trainer}~\citep{openai2026skydive}, where each target appears only after the previous one is hit. We also evaluate three selected games from \textbf{QuickGameBench}~\citep{quickgamebench2026} (Marsh Shot, Reef Keeper, and Bounce Catch), \textbf{Skydive-Arena}~\citep{nie2026miniskydive} (Visual-3), and three 60~FPS arcade games (\textbf{Whac-A-Mole}, \textbf{Neon Breakout}, and \textbf{Fruit Blitz}).
  \item \textbf{Long-horizon multi-step tasks.} We evaluate closed-loop interaction on \textbf{OSWorld-50}~\citep{xie2024osworld,aggarwal2026cuaspeedrun} for desktop tasks, \textbf{ScaleWoB-162}~\citep{scalewob2026} for mobile web applications, and \textbf{WebGames-22}~\citep{thomas2025webgames} for browser games and puzzles. For web tasks, we use \textbf{WebArena-282}, a suite built on applications from WebArena-Infinity~\citep{webarenainfinity2026}, an extension of WebArena~\citep{zhou2024webarena}. Appendix~\ref{app:subsets} describes how each suite was split.
  \item \textbf{Single-screen grounding.} We evaluate single-screen decisions on \textbf{OSWorld-G}~\citep{xie2025osworldg}, \textbf{ScreenSpot-Pro}~\citep{li2025screenspotpro}, and \textbf{ScreenSpot-v2}~\citep{wu2024osatlas}.
\end{itemize}

\textbf{Evaluation protocol.}
For multi-step tasks, we compare against native reasoning and exclude environment delays from model time. For grounding, we compare against native direct prediction. Appendix~\ref{app:results} gives the scoring and timing protocols.

\subsection{Real-Time Reactive Performance}

Table~\ref{tab:react} summarizes throughput, response latency, and live game performance on dynamic screens.

\begin{table}[!ht]
\centering
\caption{\textbf{Reactive tasks and real-time games.} Arrows indicate the preferred direction.}
\label{tab:react}
\small\renewcommand{\arraystretch}{1.14}
\setlength{\tabcolsep}{4pt}
\begin{tabular*}{\linewidth}{@{\extracolsep{\fill}}llr>{\columncolor{AccentBlue}}r>{\columncolor{AccentBlue}}r@{}}
\toprule
Benchmark & Metric & Skydive & SkyCUA-9B & SkyCUA-27B \\
\midrule
Click Grid $16\times16$ & Clicks/min $\uparrow$ & 153 & \textbf{558} & 262 \\
Aim Trainer & ms/target $\downarrow$ & 504 & \textbf{208.3} & 315.3 \\
Marsh Shot & Seconds $\downarrow$ & 10.88 & \textbf{1.25} & 1.84 \\
Reef Keeper & Score $\uparrow$ & 0.533 & \textbf{1.00} & \textbf{1.00} \\
Bounce Catch & Score $\uparrow$ & \textbf{1.00} & \textbf{1.00} & 0.03 \\
Skydive-Arena & Visual-3 score $\uparrow$ & \textbf{807.3} & 76.7 & 45.0 \\
\bottomrule
\end{tabular*}
\end{table}

Both SkyCUA models click more targets per minute and respond faster to individual targets than Skydive (Table~\ref{tab:react}). On Click Grid, SkyCUA-9B reaches 558 clicks per minute at a 100\% hit rate, compared with 309 for native direct prediction and 26 for native reasoning. At 27B, SkyCUA reaches 262 clicks per minute, up from 57 with direct prediction and 12 with native reasoning. Throughput exceeds Skydive by factors of $3.65$ and $1.71$, respectively.

On Aim Trainer, SkyCUA-9B reduces response time from 2,091~ms with native reasoning to 208.3~ms per target. SkyCUA-27B takes 315.3~ms, compared with 1,110.3~ms for direct prediction and 3,366.7~ms for native reasoning.
On QuickGameBench, both SkyCUA models finish Marsh Shot in under two seconds and score 1.00 on Reef Keeper. On Bounce Catch, the 9B model matches Skydive at 1.00, while the 27B model scores 0.03. On Skydive-Arena, SkyCUA-9B and SkyCUA-27B score 76.7 and 45.0 on Visual-3, respectively, while Skydive leads with 807.3.

\textbf{Arcade games.}
With the games running at 60 FPS, SkyCUA-9B outscores both native policies in all three episodes (Table~\ref{tab:arcade}). SkyCUA takes 68--69~ms per decision, roughly half the 135--136~ms for direct prediction.

\begin{table}[!ht]
\centering
\caption{\textbf{Arcade play at 60 FPS.} Each policy plays one episode per game. Times are per decision.}
\label{tab:arcade}
\small\renewcommand{\arraystretch}{1.14}
\setlength{\tabcolsep}{3pt}
\begin{tabular*}{\linewidth}{@{\extracolsep{\fill}}llrr>{\columncolor{AccentBlue}}rrr>{\columncolor{AccentBlue}}r@{}}
\toprule
& & \multicolumn{3}{c}{Score $\uparrow$} & \multicolumn{3}{c}{Model time (ms) $\downarrow$} \\
\cmidrule(lr){3-5}\cmidrule(l){6-8}
Game & Duration & Think & Direct & SkyCUA & Think & Direct & SkyCUA \\
\midrule
Whac-A-Mole & 20 s & 3 & 87 & \textbf{99} & 1,684 & 136 & \textbf{68} \\
Neon Breakout & 25 s & 12 & 82 & \textbf{95} & 555 & 136 & \textbf{68} \\
Fruit Blitz & 20 s & 0 & 49 & \textbf{68} & 6,763 & 135 & \textbf{69} \\
\bottomrule
\end{tabular*}
\end{table}

\subsection{Long-Horizon Task Completion}

For each suite, we report the mean task score and mean model time per task. Task time sums inference over all policy calls, including slow interventions.

\begin{table}[!ht]
\centering
\caption{\textbf{Comparison on multi-step interactive benchmarks.} $\Delta$ denotes percentage-point change relative to the same-backbone native reasoning baseline.}
\label{tab:tasks}
\setlength{\tabcolsep}{3pt}
\small\renewcommand{\arraystretch}{1.14}
\begin{tabular*}{\linewidth}{@{\extracolsep{\fill}}llr>{\columncolor{AccentBlue}}rrr>{\columncolor{AccentBlue}}r>{\color{DeepBlue}}r@{}}
\toprule
& & \multicolumn{3}{c}{Score (\%) $\uparrow$} & \multicolumn{2}{c}{Model time (s) $\downarrow$} & \\
\cmidrule(lr){3-5}\cmidrule(lr){6-7}
Backbone & Benchmark & Native & SkyCUA & $\Delta$ & Native & SkyCUA & Speedup \\
\midrule
UI-Venus-2-9B & OSWorld-50 & 51.62 & \textbf{53.62} & $+2.00$ & 138.1 & \textbf{35.1} & $3.93\times$ \\
 & ScaleWoB-162 & 74.07 & \textbf{77.78} & $+3.71$ & 18.73 & \textbf{2.78} & $6.74\times$ \\
 & WebArena-282 & 55.32 & \textbf{58.16} & $+2.84$ & 38.77 & \textbf{21.2} & $1.83\times$ \\
 & WebGames-22 & \textbf{45.45} & 40.91 & $-4.54$ & 217.2 & \textbf{31.4} & $6.92\times$ \\
\addlinespace[4pt]
Qwen3.8-27B & OSWorld-50 & 57.62 & \textbf{65.62} & $+8.00$ & 307.1 & \textbf{75.9} & $4.04\times$ \\
 & ScaleWoB-162 & 77.78 & \textbf{84.57} & $+6.79$ & 35.74 & \textbf{8.23} & $4.34\times$ \\
 & WebArena-282 & 54.26 & \textbf{62.77} & $+8.51$ & 134.0 & \textbf{32.8} & $4.09\times$ \\
 & WebGames-22 & \textbf{63.64} & 54.55 & $-9.09$ & 687.4 & \textbf{151.8} & $4.53\times$ \\
\bottomrule
\end{tabular*}
\end{table}

\begin{figure}[!ht]
  \centering
  \includegraphics[width=\linewidth]{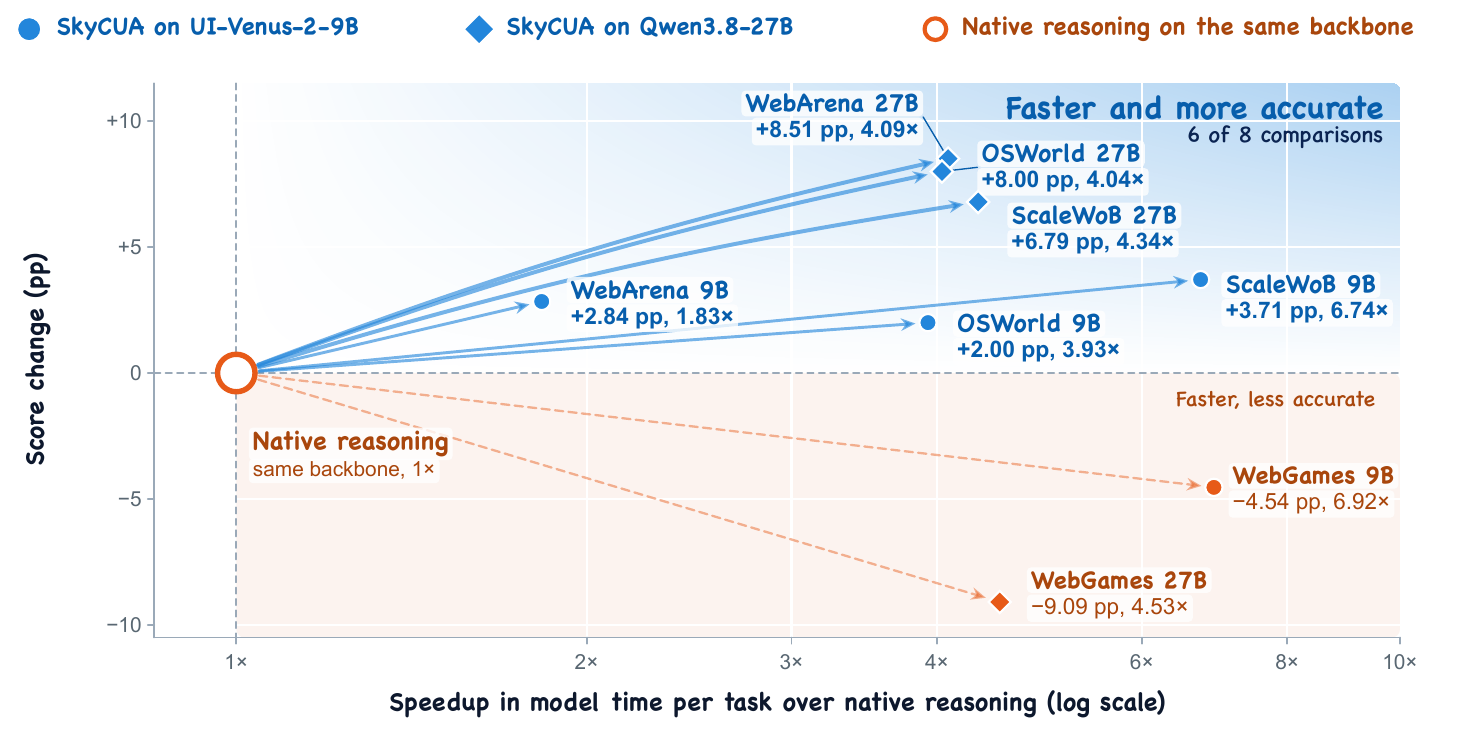}
  \caption{\textbf{Task score and speedup relative to native reasoning.} Each arrow compares SkyCUA with its own backbone on one benchmark. Scores increase in six of eight comparisons.}
  \label{fig:speed-accuracy}
\end{figure}

SkyCUA improves scores and reduces model time on OSWorld-50, ScaleWoB-162, and WebArena-282 at both scales (Table~\ref{tab:tasks}, Figure~\ref{fig:speed-accuracy}). On OSWorld-50, the 27B score rises from 57.62\% to \textbf{65.62\%} as model time falls from 307.1 to 75.9 seconds per task. On WebArena-282, 27B completion rises from 54.26\% to 62.77\% while model time falls from 134.0 to 32.8 seconds. At 9B, SkyCUA cuts model time from 38.77 to 21.2 seconds on WebArena-282 ($1.83\times$) and from 18.73 to 2.78 seconds on ScaleWoB-162 ($6.74\times$).

\textbf{Native direct prediction.}
Without explicit reasoning, UI-Venus-2-9B completes 41.49\% of WebArena-282, 61.73\% of ScaleWoB-162, and 36.36\% of WebGames-22 tasks. The corresponding rates for Qwen3.8-27B are 40.78\%, 60.49\% and 40.91\%. SkyCUA improves on direct prediction across all three suites at both scales.

\textbf{Web games.}
SkyCUA-27B solves 12 tasks on WebGames-22 (54.55\%), three more than native direct prediction and two fewer than native reasoning. Model time falls from 687.4 to 151.8 seconds per task ($4.53\times$). At 9B, SkyCUA solves nine tasks (40.91\%), one more than direct prediction and one fewer than native reasoning.

\textbf{Long-history serving efficiency.}
On fixed histories of 80 to 99 interaction steps, the optimized engine reduces replay latency by $3.38\times$ at 9B and $3.56\times$ at 27B with matching predictions on the replayed inputs (Table~\ref{tab:history}).

\begin{table}[!ht]
\centering
\caption{\textbf{Replay latency on long interaction histories of 80 to 99 steps.} Times are reported in milliseconds on identical inputs.}
\label{tab:history}
\small\renewcommand{\arraystretch}{1.14}
\begin{tabular*}{\linewidth}{@{\extracolsep{\fill}}lr>{\columncolor{AccentBlue}}r>{\color{DeepBlue}}r@{}}
\toprule
Size & Original & Optimized & Speedup \\
\midrule
9B & 545.1 & \textbf{161.3} & $3.38\times$ \\
27B & 1,566.7 & \textbf{440.1} & $3.56\times$ \\
\bottomrule
\end{tabular*}
\end{table}

\subsection{Single-Screen Grounding Analysis}

We compare SkyCUA with native direct prediction on OSWorld-G, ScreenSpot-Pro and ScreenSpot-v2~\citep{xie2025osworldg,li2025screenspotpro,wu2024osatlas}. OSWorld-G tests both target localization and refusal when the requested control is absent.

\begin{table}[!ht]
\centering
\caption{\textbf{Single-screen grounding.} Model time is measured per example.}
\label{tab:grounding}
\setlength{\tabcolsep}{3pt}
\small\renewcommand{\arraystretch}{1.14}
\begin{tabular*}{\linewidth}{@{\extracolsep{\fill}}llr>{\columncolor{AccentBlue}}rrr>{\columncolor{AccentBlue}}r>{\color{DeepBlue}}r@{}}
\toprule
& & \multicolumn{3}{c}{Score (\%) $\uparrow$} & \multicolumn{2}{c}{Model time (ms) $\downarrow$} & \\
\cmidrule(lr){3-5}\cmidrule(lr){6-7}
Backbone & Benchmark & Native & SkyCUA & $\Delta$ & Native & SkyCUA & Speedup \\
\midrule
UI-Venus-2-9B & OSWorld-G & \textbf{74.29} & 65.60 & $-8.69$ & 461 & \textbf{121} & $3.81\times$ \\
 & ScreenSpot-Pro & \textbf{70.84} & 60.59 & $-10.25$ & 618 & \textbf{213} & $2.90\times$ \\
 & ScreenSpot-v2 & \textbf{96.15} & 94.10 & $-2.05$ & 535 & \textbf{186} & $2.88\times$ \\
\addlinespace[4pt]
Qwen3.8-27B & OSWorld-G & \textbf{70.39} & 69.15 & $-1.24$ & 915 & \textbf{287} & $3.19\times$ \\
 & ScreenSpot-Pro & \textbf{66.86} & 66.79 & $-0.07$ & 1,146 & \textbf{528} & $2.17\times$ \\
 & ScreenSpot-v2 & \textbf{96.54} & 94.50 & $-2.04$ & 1,055 & \textbf{485} & $2.18\times$ \\
\bottomrule
\end{tabular*}
\end{table}

SkyCUA is $2.17$--$3.81\times$ faster than native direct prediction (Table~\ref{tab:grounding}). On ScreenSpot-Pro, the score gap narrows from 10.25 percentage points at 9B to 0.07 at 27B.

\subsection{Slow-Policy Intervention Analysis}

One desktop episode illustrates how an intervention can change the action strategy. Asked to select all 27 items, the fast policy clicked eight items individually. The slow policy then selected all items with a single \texttt{Ctrl+A} command.

This example distinguishes the two sources of supervision. In Stage~3, a teacher can explain why the current screen calls for selecting all items. In Stage~4, a plan from an earlier step may specify which items to select.

%% file: sections/discussion.tex
\section{Discussion and Future Directions}
\label{sec:discussion}

\textbf{From Reactive Actions to Continuous Interaction.}
SkyCUA enables rapid action prediction within a discrete observation--action loop. In continuously evolving environments, however, the screen may change while an agent is still reasoning or executing an action. Moving towards continuous interaction raises a fundamental question of how perception, reasoning, and action can operate concurrently while maintaining coherent behavior over time.

\textbf{Learning When to Think.}
The computational demands of computer use vary considerably across tasks and interaction steps. Routine operations often require little deliberation, whereas strategic decisions may benefit from additional reasoning. An important direction is to understand how agents can autonomously determine when to reason, how much computation to allocate, and when to act, balancing decision quality against the cost of delayed execution.

\textbf{Efficient KV Cache Reuse under Bidirectional Attention.}
The engine reuses visual encoder outputs across steps (Appendix~\ref{app:serving}). In the 9B decoder, bidirectional attention lets visual tokens, instructions, and learned slots inform one another. A new observation can therefore change the representations of earlier tokens, complicating exact reuse of the decoder's key--value (KV) cache across steps. How much of the previous computation can an agent reuse while preserving the benefits of bidirectional attention?

\textbf{Joint Training of Fast and Slow Policies.}
SkyCUA builds both policies on a frozen vision-language backbone, preserving its native reasoning capabilities while enabling efficient adaptation. An open question is whether jointly optimizing the shared backbone and both policies can further improve their capabilities and coordination. In particular, can the same representations support faster reactive control while preserving the model's ability to reason explicitly?

%% file: sections/06_conclusion.tex
\section{Conclusion}
\label{sec:conclusion}

SkyCUA combines one-pass click prediction with on-demand reasoning on a shared frozen vision-language backbone. The fast policy learns from a teacher's pre-action state, and the slow policy can intervene for one step and leave a plan for subsequent actions. Across both model scales, SkyCUA reduces model time on all eight multi-step comparisons and improves scores in six. WebGames-22 favors native reasoning at both scales. On single-screen tasks, the speed--accuracy trade-off varies across backbones and benchmarks.

%% file: sections/99_appendix.tex
\section{Implementation Details}
\label{app:details}
\subsection{Action prediction}
\label{app:training}

\textbf{Shared weights.}
Both routes read the task and the interaction history. The fast route adds trainable slots and low-rank adapters. The original backbone stays fixed. The slow route uses the backbone's original attention mask and language head. The fast route also keeps access to the language head for actions with an open text field. A click only needs the operation and location predictions.

\textbf{Context and coordinates.}
The 9B fast path uses a bidirectional prefix through the action slot, so visual tokens can attend to the task and learned slots. Historical screens provide context, while only the current screenshot supplies candidate click locations. The optional text writer uses causal attention.

\textbf{Within-patch prediction.}
For each neighbor we subtract the winning patch score and clip the difference to $[-10,10]$. We zero out missing neighbors. The offset head combines horizontal and vertical scores with a learned residual for each of the 64 cells. A cell at column $u$ and row $v$ receives the score $a_u+b_v+r_{uv}$. For a 9B drag, the endpoint query includes the selected start feature. It uses the pointer alone for patch selection. The start and end share the offset head.

\subsection{Learning from additional context}
\label{app:status}

\textbf{Teacher targets.}
In Stage~3, the teacher reads the observation and rationale. We take its hidden state immediately before the first command token as the target and stop gradients through it. The fast policy sees the same observation history without the rationale. All examples contribute to action supervision. For examples with a valid teacher state, we also minimize cosine distance plus 0.1 times the mean smooth L1 loss on layer-normalized states.

\textbf{Paired training examples.}
In the optional Stage~4 training variant, the two views share the same fast policy and target action. We form a plan-free view only when the task and retained history specify that action. For instance, if the task requests a PDF, we can omit a reminder to choose PDF from an export menu. At inference, any plan available to the fast policy comes from an earlier slow-policy intervention.

\textbf{Automatic routing.}
The controller evaluates the fast proposal before execution. For a distribution $p$ over $n$ valid choices, we normalize its entropy by $\log(\max(2,n))$. The controller can also use the gap between the two highest operation probabilities and, for actions that require a point, the spatial entropy. Repeated actions without progress can trigger an intervention even when the fast policy is confident. When the controller invokes the slow policy, its action replaces the fast proposal. The environment receives one action, and control returns to the fast policy on the next observation.

\clearpage
\section{Evaluation Details}
\label{app:results}

\subsection{Multi-step benchmark subsets}
\label{app:subsets}

Table~\ref{tab:tasks} covers four suites. Depending on the benchmark, we hold out individual tasks, entire applications, or game families.

\begin{itemize}
  \item \textbf{OSWorld-50.} We use the OSWorld~\citep{xie2024osworld} subset from \textit{cua-speedrun}~\citep{aggarwal2026cuaspeedrun}. Its selection procedure minimizes the energy distance between agent score distributions on the subset and the full benchmark. We follow the manifest order for \texttt{test\_nogdrive} at commit \texttt{315a7603}. The subset contains 45 feasible and 5 infeasible tasks across ten domains. It covers LibreOffice Calc (10), Impress (7), multi-application tasks (7), Chrome (5), Writer (5), Thunderbird (5), GIMP (4), VLC (3), VS~Code (3), and OS tasks (1).
  \item \textbf{ScaleWoB-162.} We use all 162 tasks across 66 mobile web applications in the official validation split~\citep{scalewob2026}. The default training and validation splits share no \texttt{(env\_id, task\_id)} pairs.
  \item \textbf{WebArena-282.} We construct this suite from 13 WebArena-Infinity applications~\citep{webarenainfinity2026}. We hold out 12 tasks on each of ten training applications and remove near-duplicate training tasks with Jaccard similarity above 0.45 to a held-out task. The three held-out applications contribute 162 tasks, comprising 90 standard tasks and 72 additional tasks balanced by difficulty (24 per application).
  \item \textbf{WebGames-22.} Of the 159 routes in WebGames~\citep{thomas2025webgames}, nine are helper routes. We group the remaining 150 challenges by game family and exclude nine families that require interactions such as CAPTCHA completion, file uploads, or printing. We split the 44 eligible families evenly between training and validation, keeping all difficulty variants of a family together. We evaluate the base challenge from each of the 22 validation families.
\end{itemize}

\subsection{Scoring and timing}

OSWorld-50 averages fractional credit across 50 desktop tasks. ScaleWoB-162, WebArena-282, and WebGames-22 report the fraction of tasks completed. Native reasoning on UI-Venus-2-9B uses an 8,192-token budget.

For Table~\ref{tab:tasks}, we sum model time across all decisions in a task and average these totals over tasks. We exclude time spent waiting for the environment. For Table~\ref{tab:grounding}, each example requires one prediction. The OSWorld-G score is the fraction of correct responses across 510 localization examples and 54 refusal examples.

In Table~\ref{tab:arcade}, the games run at 60 frames per second. Each policy plays one timed episode per game from the same initial state with random seed 42. We measure model time per decision and record the score at the end of the episode.

\subsection{Serving long histories}\label{app:serving}

Consecutive steps often share screenshots. To avoid encoding them repeatedly, the optimized engine stores each screenshot's merged visual embeddings and pre-merger features in a least recently used (LRU) cache. At each step, the language decoder processes the merged embeddings with the updated context to recompute $F$ and $h_t$. Only the current screenshot supplies pre-merger features for local refinement. The engine also replays recurring prefill operations using CUDA graphs.

Table~\ref{tab:history} compares the original and optimized serving configurations on identical histories of 80 to 99 interaction steps. The step count measures trajectory length. The policy retains only a subset of those screenshots as visual context. Both configurations produced the same predictions on the replayed inputs.

Table~\ref{tab:tasks} measures model time over complete tasks, where the policies may follow different trajectories and take different numbers of steps.